\documentclass[letterpaper]{article} 
\usepackage{aaai2027}  
\usepackage[hyphens]{url}  
\usepackage{graphicx} 
\usepackage{natbib}  
\usepackage{caption} 
\usepackage{algorithm}
\usepackage{algorithmic}

\usepackage{newfloat}
\usepackage{makecell}
\usepackage{listings}
\DeclareCaptionStyle{ruled}{labelfont=normalfont,labelsep=colon,strut=off} 
\floatstyle{ruled}
\newfloat{listing}{tb}{lst}{}
\floatname{listing}{Listing}

\usepackage{booktabs}
\usepackage{amsmath}
\usepackage{amssymb}
\usepackage{xcolor}

\title{SODA: Learning from Annotation Disagreement for Reliable Automated Assistance in Sperm Morphology Assessment}
\author{
    Jeehyo Jeon\textsuperscript{\rm 1},
    Sangho Lee\textsuperscript{\rm 2},
    Yerim Kim\textsuperscript{\rm 1},
    Joon Seo\textsuperscript{\rm 2},
    Hyeonji Go\textsuperscript{\rm 2},
    Kyoung Hee Choi\textsuperscript{\rm 2},
    Saeim Yoo\textsuperscript{\rm 2},
    Seong Yeon Park\textsuperscript{\rm 2},
    Hye Jin Choi\textsuperscript{\rm 2},
    Jungho Ahn\textsuperscript{\rm 3},
    Jee Hyun Kim\textsuperscript{\rm 2}\corresponding,
    Susik Yoon\textsuperscript{\rm 1}\corresponding
}
\affiliations{
    \textsuperscript{\rm 1}Department of Computer Science and Engineering, Korea University, Seoul, Korea,\\
    \textsuperscript{\rm 2}CHA University Fertility Center Bundang, Seongnam, Korea,\\
    \textsuperscript{\rm 3}Department of Biophysics, Sungkyunkwan University, Suwon, Korea\\

    \{cordelia0626, susik\}@korea.ac.kr, sangho@chamc.co.kr, jeehyun678@cha.ac.kr
}

\begin{document}

\maketitle

\begin{abstract}
Semen analysis serves as the primary diagnostic tool for male infertility, yet the core task of sperm morphology assessment remains a significant clinical bottleneck.
Current practices rely on labor-intensive manual screening based on the qualitative WHO strict morphology criteria, which is inherently prone to observer variability and inefficient for large-scale analysis.
Existing automated methods fall short of clinical deployment, primarily because they rely on oversimplified, pre-cropped, and single-labeled datasets that do not reflect the complexity and inter-observer disagreement of raw clinical images.
They overlook the ambiguity of sperm head morphology under severe class imbalance, a key challenge for reliably supporting the clinical workflow.
To bridge this gap, we introduce SODA, a disagreement-aware framework for sperm morphology classification directly from full microscopy images.
Leveraging a high-fidelity clinical dataset curated by five embryologists, our pipeline integrates sperm localization with head alignment and Beta-Binomial modeling to capture annotator disagreement under severe class imbalance.
Experimental results show strong performance with AUC of 0.913 and NLL of 0.716 for normality classification and vote distribution modeling, respectively. 
SODA prioritizes 80.3\% of contested cases within the highest-disagreement tier. We further demonstrate its practical application through a clinical interface designed for disagreement-guided expert review.
\end{abstract}

\begin{links}
    \link{Code \& Extended Version}{https://github.com/jeehyojeon/SODA}
    \link{Dataset}{https://xyg11x.s.gy/soda-aaai}
\end{links}

\section{Introduction}

\begin{figure}
    \centering
    \includegraphics[width=\columnwidth]{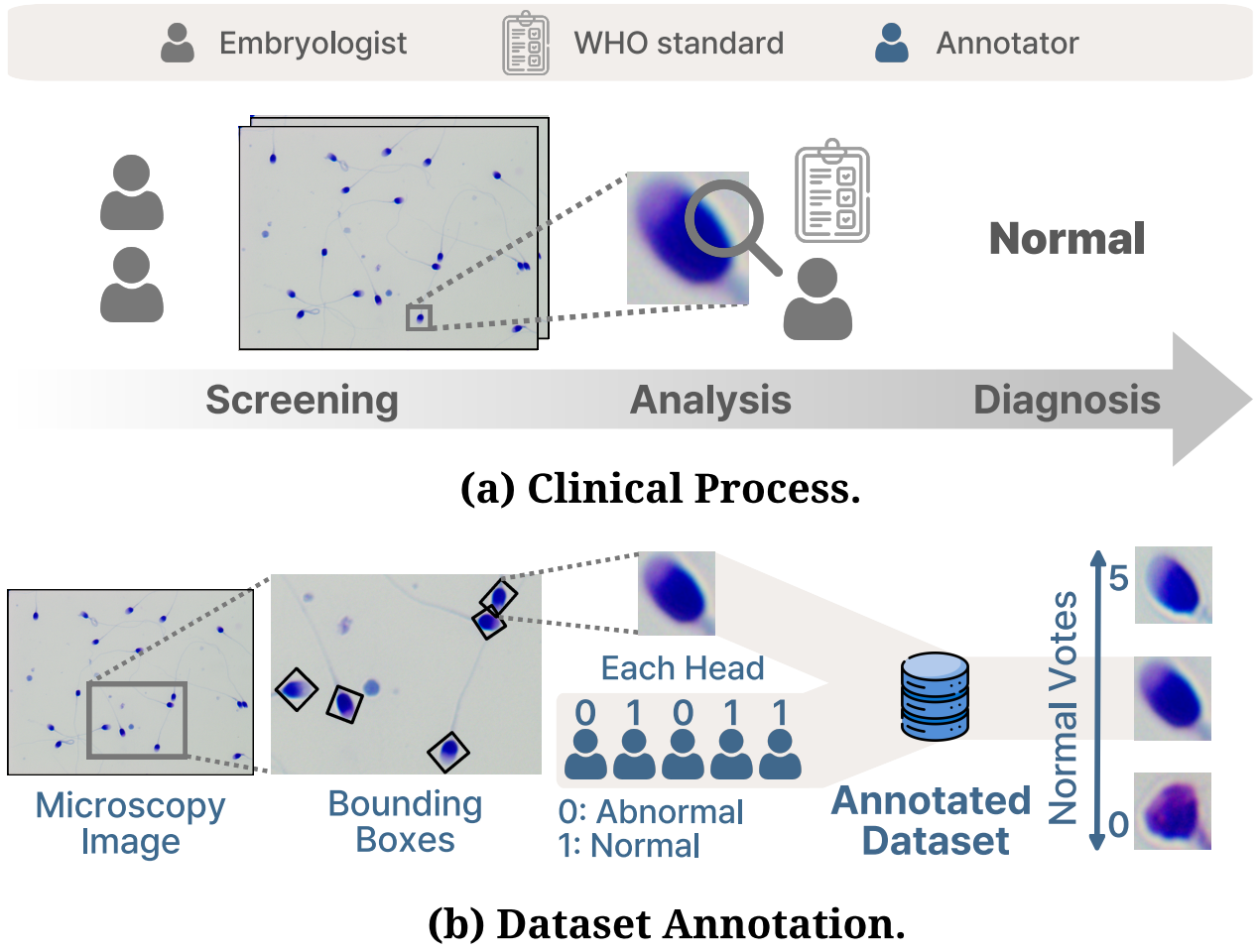}
    \caption{Overview of the clinical process for strict sperm morphology assessment and our dataset collection process.}
    \label{fig:annotation}
\end{figure}

Semen analysis, particularly strict sperm morphology assessment, is the cornerstone of initial diagnostic workup for male factor infertility~\cite{who2021,morphology}.
While computer-assisted semen analysis (CASA) systems are widely adopted for quantifying sperm concentration and motility, morphology assessment still relies on manual visual inspection by embryologists following the descriptive WHO guidelines~\cite{who2021lab} (Fig.~\ref{fig:annotation}(a)) to derive the normal sperm morphology ratio.



Sperm morphology classification in clinical practice exhibits extreme class imbalance and substantial annotation ambiguity. Morphologically normal sperm often constitute a small proportion of clinical samples, resulting in a highly imbalanced distribution between normal and abnormal sperm.
While the WHO criteria evaluate abnormalities across multiple sperm structures, inter-observer disagreement predominantly arises from the assessment of borderline head and neck morphology~\cite{auger2010}. Consequently, uncertainty in the manual evaluation process introduces substantial intra- and inter-observer variability in normality classification. Coupled with the limited throughput of manual assessment in high-volume clinical settings, these challenges highlight the need for reliable automated decision support systems.

More broadly in medical image analysis, class imbalance and inter-annotator disagreement are prevalent issues for automating morphological assessment. Severe class imbalance is pervasive due to the natural scarcity of rare phenotypes, motivating a wide range of imbalance-aware learning strategies~\cite{imbalance-aaai1,imbalance-aaai2, imbalance-miccai3}. Furthermore, prior studies have shown that qualitative diagnostic criteria often lead to substantial inter-expert disagreement and intra-class variability, creating a notable discrepancy between real-world clinical workflows and automated frameworks~\cite{ambiguity-aaai1,ambiguity-aaai2,ambiguity-miccai3}. However, despite its clinical importance, the simultaneous consideration of both challenges in sperm morphology classification remains underexplored.


Existing studies on sperm morphology classification do not fully reflect real-world clinical workflows. Most assume that sperm instances are pre-localized and focus on fine-grained abnormality subclass classification~\cite{riordon2019,sapkota2024shmc,kilicc2025}, rather than localizing individual sperm directly from full microscopy images and assessing morphological normality, which are the primary clinical tasks.
Existing public sperm morphology datasets are prepared and evaluated under relatively balanced class distributions~\cite{hushem,smids}, failing to reflect the severe class imbalance encountered in routine clinical practice.
Furthermore, these datasets are typically annotated by a single observer or provide only consensus labels~\cite{chang2017scian,hushem,smids}, overlooking the clinically meaningful annotation ambiguity arising from inter-observer disagreement in borderline cases. Together, these limitations motivate a unified framework that jointly performs sperm localization and normality assessment while explicitly modeling annotator disagreement under class imbalance, enabling more clinically effective automated decision support.


To this end, we curate a high-quality multi-annotated dataset (Fig.~\ref{fig:annotation}b) and propose SODA (\underline{S}perm m\underline{O}rphology \underline{D}isagreement-aware \underline{A}ssistant), a framework to jointly handle localization and disagreement-aware classification from full microscopy images, supporting scalable assistance for semen analysis. Our contributions are threefold:
\begin{itemize}
    \item \textit{(Realistic Data)} We release a publicly available dataset collected at a fertility center, comprising 555 high-fidelity microscopy images with 4,819 sperm instances independently annotated by five embryologists. It preserves clinically realistic class imbalance and annotation disagreement, establishing a realistic benchmark for automated sperm morphology assessment.
    \item \textit{(Clinically Relevant Pipeline)} We develop a two-stage pipeline that jointly performs sperm localization, head alignment, and disagreement-aware normality assessment via Beta-Binomial modeling, enabling robust morphology assessment under severe class imbalance and annotation variability.
    \item \textit{(Clinical Impact)} SODA achieves accurate normality classification and vote modeling (AUC of 0.913 and NLL of 0.716), retrieving 80.3\% of contested cases within the top one-third. We further demonstrate disagreement-guided prioritization through a clinical interface.
\end{itemize}

\begin{figure*}
    \centering
    \includegraphics[width=\linewidth]{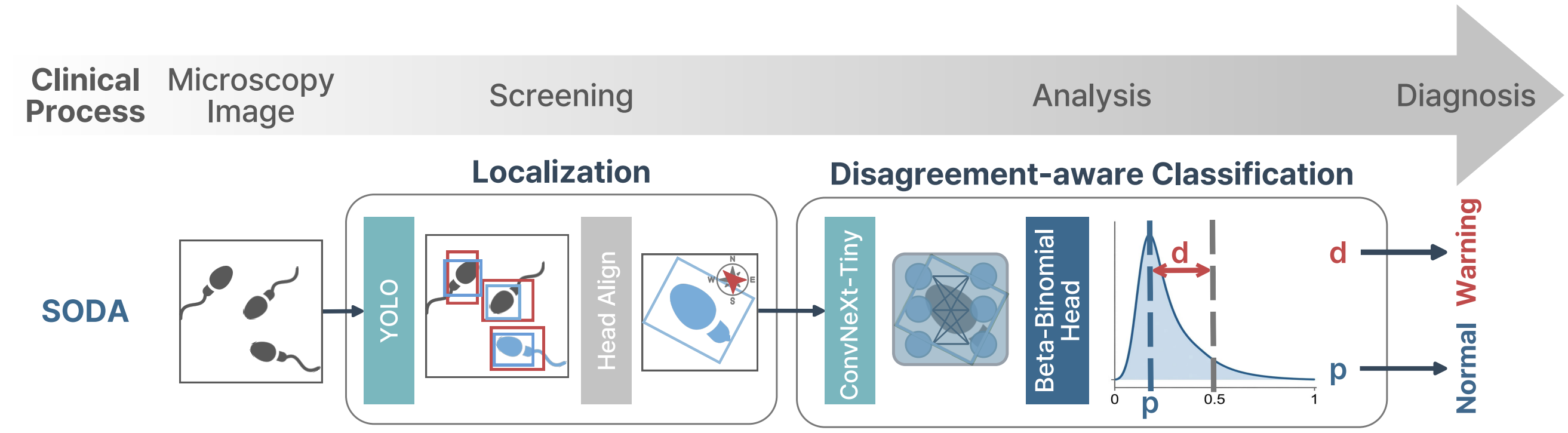}
    \caption{Full pipeline of SODA.}
    \label{fig:pipeline}
\end{figure*}

\section{Related Work}

\subsubsection{Automated Sperm Morphology Assessment}

Deep learning has advanced automated sperm morphology assessment through automatic feature learning.
Early studies evolved from handcrafted feature-based methods~\cite{shaker2017dictionary} to CNN-based classifiers~\cite{riordon2019,ilhan2019loc-cls,liu2021automatic}.
Recent studies adopted morphology-aware inductive biases, such as localization, segmentation guidance, and attention mechanisms, to improve representation learning~\cite{zhang2022improving,sapkota2024shmc,kilicc2025,varzaneh2026}.

Several public datasets have been introduced for computer-assisted sperm analysis, including SCIAN~\cite{chang2017scian}, HuSHeM~\cite{hushem}, and SMIDS~\cite{smids}. 
However, these benchmarks typically rely on consensus labels, limiting the characterization of inter-annotator disagreement and uncertainty in borderline morphology.
Although recent efforts incorporated multi-observer annotations~\cite{shahali2024}, the dataset was collected from live unstained full-sperm images rather than clinically used stained microscopy, potentially limiting visualization of subtle morphological features in the sperm head and neck.
Existing methods largely focus on classification using aggregated labels, leaving explicit modeling of inter-annotator disagreement in borderline morphological cases underexplored.

\subsubsection{Learning from Multiple Annotators}

Annotator disagreement is increasingly recognized as a signal of inherent ambiguity rather than annotation noise, motivating explicit modeling of multiple expert judgments~\cite{uma2021learning,peterson2019human}.
Early approaches primarily model annotator reliability or bias to recover a latent consensus label, including probabilistic crowd learning~\cite{raykar2010learning}, neural aggregation with CrowdLayer~\cite{rodrigues2018crowd}, and confusion-matrix-based annotator modeling~\cite{tanno2019confusion}.
More recent studies explicitly model expert label distributions in medical imaging~\cite{linmans2024latent}, including Beta-Binomial modeling of annotator votes in surgical assessment~\cite{nowak2026b2loss}.

Complementary uncertainty estimation methods, including evidential learning~\cite{sensoy2018evidential}, MC-Dropout~\cite{gal2016dropout}, and deep ensembles~\cite{lakshminarayanan2017simple}, quantify model uncertainty but do not explicitly capture heterogeneous expert decisions.
Recent studies have shown that calibration based solely on aggregated labels can be misleading when disagreement is intrinsic~\cite{baan2022stop}.
SODA integrates expert vote modeling into a full-image morphology assessment pipeline, leveraging annotator disagreement to guide expert review toward ambiguous cases.

\section{Methodology}

\subsection{Overview}

\subsubsection{Dataset Collection}

We curated a high-resolution dataset of 555 microscopy images ($2560 \times 1920$ pixels) acquired at $200\times$ magnification from 16 patients. 
Each raw image $X_i$ contains multiple sperm instances, where the $j$-th instance $s_j^i$ is manually annotated with a bounding box $b_j^i$ tightly enclosing the head and neck regions with a consistent orientation to facilitate stable feature extraction. 
For each instance, five embryologists independently provided binary labels $a_{j,k}^i \in \{0, 1\}$ (1: normal), resulting in an instance-specific normality annotation vector $\mathbf{a}_j^i = (a_{j,1}^i, \dots, a_{j,5}^i)$. 
Morphological normality was assessed following the sixth edition of the WHO guidelines~\cite{who2021lab}, focusing on head and neck morphology.

Overall agreement among the five embryologists yielded a Fleiss' $\kappa$ of $0.423$, while pairwise Cohen's $\kappa$ ranged from $0.302$ to $0.654$, indicating substantial pairwise variability.
The final dataset of 4,819 instances reflects the class imbalance inherent in clinical screening, with 1,142 (23.7\%) non-unanimous samples.

For each instance, we summarize the annotations by the normal vote count $n_j^i=\sum_{k=1}^{K}a_{j,k}^i$, with $K=5$,
which preserves the distribution of annotator opinions beyond a single consensus label. 
Table~\ref{tab:vote-dist} summarizes the vote distribution. 
The majority label,
$y_j^i=\mathbb{I}\!\left[n_j^i>\frac{K}{2}\right],$
serves as the reference for binary normality evaluation.
Under this criterion, only 8.4\% (404/4,819) of instances are classified as normal.

\begin{table}[t]
\centering
\resizebox{\columnwidth}{!}{%
\begin{tabular}{lrrrrrr}
\toprule
$n$ (normal votes) & 0 & 1 & 2 & 3 & 4 & 5 \\
\midrule
Instances & 3556 & 572 & 287 & 184 & 99 & 121 \\
\% of corpus & 73.79 & 11.87 & 5.96 & 3.82 & 2.05 & 2.51 \\
\bottomrule
\end{tabular}
}
\caption{Distribution of the normal votes $n$ over the dataset.}
\label{tab:vote-dist}
\end{table}

\subsubsection{Full SODA Pipeline}

Fig.~\ref{fig:pipeline} illustrates the two-stage pipeline of SODA, which consists of sperm head localization in raw microscopy images followed by instance-level, disagreement-aware normality classification.
During training, the model leverages ground-truth bounding boxes for localization along with head alignment for spatial normalization. 
Multi-annotator normal votes are modeled using a Beta-Binomial distribution to capture annotation disagreement under severe class imbalance.
During inference, reflecting clinical processes, sperm instances identified by the localization module are passed to the classification module, which assigns normality and disagreement scores.

\subsection{Localization and Alignment} 

Given an input $X_i$, a YOLO-based detector~\cite{yolo} $D_\phi$ predicts sperm head bounding boxes $\{\hat{b}_j^i\} = D_\phi(X_i)$. 
Minimizing the discrepancies between $\hat{b}_j^i$ and $b_j^i$ is critical to mitigating morphological feature shift during disagreement-aware classification.
To promote tighter bounding boxes, we reweight the localization loss:
\begin{equation}
\mathcal{L}_{\text{loc}} 
= \lambda_{\text{box}}\mathcal{L}_{\text{box}} 
+ \lambda_{\text{dfl}}\mathcal{L}_{\text{dfl}} 
+ \lambda_{\text{cls}}\mathcal{L}_{\text{cls}},
\end{equation}
where $\mathcal{L}_{\text{box}}$ is the Complete-IoU loss, which jointly considers overlap area, center distance, and aspect ratio for accurate box regression; 
$\mathcal{L}_{\text{dfl}}$ is the Distribution Focal Loss (DFL), which models box boundary localization as a discrete probability distribution for refined boundary estimation; 
and $\mathcal{L}_{\text{cls}}$ is the classification loss for distinguishing sperm heads from non-sperm regions, which suppresses non-sperm detections, with balancing coefficients $\lambda_{\text{box}}$, $\lambda_{\text{dfl}}$, and $\lambda_{\text{cls}}$.

For each sperm head crop $\hat{s}_j^i$ extracted using a predicted bounding box $\hat{b}_j^i$, blue-channel foreground pixels are used to identify the neck region as a directional anchor.
To ensure consistent orientation across instances, the crop is rotated about its center to align the center-to-anchor vector with a canonical direction of $45^\circ$ (toward the lower-right corner), yielding $\tilde{s}_j^i$.
Ground-truth training crops are instead aligned using expert-annotated oriented bounding boxes.
During training, horizontal and vertical flips are applied to improve generalization while preserving morphological validity.

\subsection{Disagreement-Aware Classification}

Each aligned sperm crop $\tilde{s}_j^i$ from the localization module is denoted by $\tilde{s}$ hereafter for brevity.
It is encoded by the ConvNeXt-Tiny backbone~\cite{convnext} $F_{\theta}$, producing $z=\mathrm{GAP}\!\left(F_{\theta}(\tilde{s})\right)\in\mathbb{R}^{768}$.
A linear prediction head $g_{\psi}$ maps $z$ to $(u_1,u_2)$, which are transformed into the mean normality probability
$\hat{p}=\sigma(u_1)$ and concentration
$\hat{\kappa}=\mathrm{softplus}(u_2)+\varepsilon$ where $\varepsilon$ is a small positive constant. 
The Beta parameters are then defined as $\alpha=\hat{p}\hat{\kappa}$ and $\beta=(1-\hat{p})\hat{\kappa}$, where $\hat{p}=\frac{\alpha}{\alpha+\beta}$ represents the probability of normal votes and $\hat{\kappa}=\alpha+\beta$ controls the distribution concentration.
Unlike soft-label BCE, which corresponds to Binomial likelihood optimization, Beta-Binomial modeling introduces a learnable concentration parameter $\hat{\kappa}$ to capture extra-Binomial dispersion in annotator votes.

The latent normality probability is modeled as
$\pi\sim\mathrm{Beta}(\alpha,\beta)$.
Given $\pi$, the $K$ annotator votes are conditionally independent Bernoulli observations, yielding
$n\mid\pi\sim\mathrm{Binomial}(K,\pi)$.
Marginalizing over $\pi$ yields the closed-form Beta-Binomial likelihood using the Beta function:
\begin{align}
p(n\mid\alpha,\beta)
&=
\binom{K}{n}
\frac{\text{Beta}(\alpha+n,\beta+K-n)}
{\text{Beta}(\alpha,\beta)}.
\end{align}

The classifier is trained by minimizing the mean negative log-likelihood over the observed vote counts:
\begin{equation}
\mathcal{L}_{\mathrm{BB}}
=
-\frac{1}{|\mathcal{D}|}
\sum_{(\tilde{s},n)\in\mathcal{D}}
\log p(n|\alpha_{\tilde{s}},\beta_{\tilde{s}}),
\end{equation}
where $\mathcal{D}$ denotes the set of aligned crops paired with their corresponding normal vote counts.

\subsubsection{Normality Score}

During inference, the trained classifier predicts the expected normality probability \(\hat{p}\), which is used as the primary classification score.
A higher \(\hat{p}\) indicates a higher likelihood that the sperm instance is classified as normal.
The final binary prediction is obtained by applying a decision threshold to \(\hat{p}\).

\subsubsection{Disagreement Score}

Beyond binary classification, SODA uses an auxiliary disagreement score to prioritize instances for observer review:
\begin{equation}
d=1-2\left|\hat{p}-\frac{1}{2}\right|\in[0,1],
\label{eq:score}
\end{equation}
where larger values indicate higher expected disagreement. The score is used only for review prioritization, while \(\hat{p}\) remains the primary classification output.
While $\hat{\kappa}$ captures dispersion beyond the mean, we use $\hat{p}$-based disagreement for review prioritization, separating ambiguity ranking from vote distribution modeling.

\section{Experiments}

\subsection{Setup}

We split the dataset at the patient level into training, validation, and test sets, comprising 9, 4, and 3 patients (347/108/82 FOVs; 3,205/698/645 instances), respectively.
An additional 18 FOVs (151 instances) were reserved for an internal system demonstration.
The ConvNeXt-Tiny backbone was initialized with ImageNet pretrained weights, and all crops were resized to $224\times224$ pixels before classification.
We compare SODA with representative sperm morphology classifiers and general disagreement modeling baselines under the same binary normality classification setting.
All models were trained under a unified protocol while preserving method-specific settings.
Hyperparameters, checkpoints, and thresholds were selected according to each method's validation objective. 
The classification models were trained with ground-truth bounding box (GT-bbox) crops and evaluated using automatically detected crops (Detect-bbox) in the main setting, reflecting a practical deployment setting.
For Detect-bbox evaluation, we use 640 detected sperm crops matched one-to-one with their corresponding ground-truth instances, using a detection confidence threshold of 0.25 and an IoU threshold of 0.5.

For SODA, we used negative log-likelihood (NLL) of the Beta-Binomial distribution for model selection and set thresholds by maximizing validation $F_2$ score. 
We initialized YOLO11n with weights pretrained on SCIAN~\cite{chang2017scian} and fine-tuned it on the training split of our dataset using localization-focused loss weights $(\lambda_{\text{box}}, \lambda_{\text{dfl}}, \lambda_{\text{cls}})=(12.0,2.5,0.5)$ to encourage tight bounding boxes.
The classification model was optimized using Adam with a learning rate of $2\times10^{-5}$, a weight decay of $10^{-4}$, and a batch size of 32 for 30 epochs with early stopping patience of 10.
Experiments were repeated over five random seeds, and we report the mean $\pm$ standard deviation.

We evaluate model performance from two perspectives: normality classification and observer disagreement modeling.
For normality classification, we report AUC$_{\mathrm{norm}}$ and $F_2$ score, reflecting the clinical priority of achieving high recall.
For disagreement modeling, we report vote NLL, AUC$_{\mathrm{dis}}$ for non-unanimous ($0<n<5$) vs. unanimous ($n=0,5$) instances, and IntCal$_{\mathrm{cont}}$ with 90\% randomized-PIT coverage error on $n=2,3$.

\begin{table}[t]
\centering
\resizebox{\linewidth}{!}{
\begin{tabular}{lcc}
\toprule
Method & AUC$_{\mathrm{norm}}\uparrow$ & F$_2\uparrow$ \\
\midrule
\cite{riordon2019} & \underline{0.893 $\pm$ 0.013} & \underline{0.430 $\pm$ 0.071}  \\
\cite{liu2021automatic} & 0.685 $\pm$ 0.046 & 0.237 $\pm$ 0.022 \\
\cite{zhang2022improving} & 0.783 $\pm$ 0.053 & 0.268 $\pm$ 0.062 \\
\cite{shahali2024} & 0.880 $\pm$ 0.014 & 0.429 $\pm$ 0.049 \\
\cite{kilicc2025} & 0.735 $\pm$ 0.059 & 0.229 $\pm$ 0.027 \\
\cite{varzaneh2026} & 0.601 $\pm$ 0.151 & 0.206 $\pm$ 0.043 \\
\midrule
SODA (ours) & \textbf{0.913 $\pm$ 0.004} & \textbf{0.506 $\pm$ 0.020} \\
\bottomrule
\end{tabular}}
\caption{Comparison with existing sperm morphology classification methods.}
\label{tab:sperm_baseline}
\end{table}

\begin{table}[t]
\centering
\resizebox{\linewidth}{!}{
\begin{tabular}{lcccc}
\toprule
Method & AUC$_{\mathrm{norm}}$$\uparrow$ & $F_2$$\uparrow$ & AUC$_{\mathrm{dis}}$$\uparrow$ & NLL$\downarrow$ \\
\midrule
SODA (full) 
& \makecell{\textbf{0.913}\\[-1mm]\scriptsize($\pm$0.004)} 
& \makecell{\textbf{0.506}\\[-1mm]\scriptsize($\pm$0.020)} 
& \makecell{\textbf{0.828}\\[-1mm]\scriptsize($\pm$0.007)} 
& \makecell{\textbf{0.716}\\[-1mm]\scriptsize($\pm$0.029)} \\

w/o augmentation 
& \makecell{0.833\\[-1mm]\scriptsize($\pm$0.009)} 
& \makecell{0.278\\[-1mm]\scriptsize($\pm$0.049)} 
& \makecell{0.737\\[-1mm]\scriptsize($\pm$0.018)} 
& \makecell{0.885\\[-1mm]\scriptsize($\pm$0.070)} \\

w/o head alignment
& \makecell{\underline{0.890}\\[-1mm]\scriptsize($\pm$0.011)} 
& \makecell{\underline{0.432}\\[-1mm]\scriptsize($\pm$0.037)} 
& \makecell{\underline{0.824}\\[-1mm]\scriptsize($\pm$0.014)} 
& \makecell{\underline{0.731}\\[-1mm]\scriptsize($\pm$0.051)} \\
\bottomrule
\end{tabular}
}
\caption{Ablation of SODA components.}
\label{tab:ablation}
\end{table}

\subsection{Quantitative Analysis}

\subsubsection{Overall Performance and Generalization}
The results in Table~\ref{tab:sperm_baseline} show that SODA achieves the best performance among compared sperm morphology classifiers, indicating reliable classification under severe class imbalance.
High AUC$_{\mathrm{norm}}$ and $F_2$ scores confirm effective discrimination and recall-oriented retrieval of normal sperm.
Results demonstrate the effectiveness of explicitly modeling annotator disagreement.
SODA provides uncertainty-aware supervision while maintaining highly competitive normality classification performance under clinically realistic conditions.

Ablation studies in Table~\ref{tab:ablation} confirm the contributions of augmentation and head alignment.
Removing augmentation degrades both normality classification and disagreement estimation, highlighting its importance for robust learning under limited and imbalanced data.
The removal of head alignment also reduces performance, indicating the importance of consistent sperm morphology representation. 
Our detector localizes 99.2\% (640/645) of annotated spermatozoa, compared with 8.4\% (54/645) for vanilla YOLO11n, highlighting the importance of domain-specific training.

We also compare existing disagreement and uncertainty modeling approaches in Table~\ref{tab:disagreement_comparison}. SODA achieves the lowest NLL among disagreement modeling baselines, with competitive disagreement ranking and interval calibration.
MC-Dropout~\cite{gal2016dropout} and Deep Ensemble~\cite{lakshminarayanan2017simple} variants built on top of SODA further improve uncertainty estimation, demonstrating the extensibility of our framework, but incurring additional overhead compared with SODA.

Table~\ref{tab:lopo} evaluates generalization across different splitting protocols. 
While the instance split allows potential patient-specific information sharing, the original split and leave-one-patient-out (LOPO) assess robustness to unseen patients through patient-disjoint evaluation.
Threshold-dependent metrics such as $F_2$ are excluded to facilitate comparison across test sets.
SODA maintains both normality classification and disagreement modeling performance under patient-level distribution shifts.

\begin{table}[t]
\centering
\resizebox{\linewidth}{!}{
\begin{tabular}{lccc}
\toprule
Method & AUC$_{\mathrm{dis}}$ $\uparrow$ & NLL $\downarrow$ & IntCal$_{\mathrm{cont}}$ $\downarrow$ \\
\midrule
\multicolumn{4}{l}{\textit{(a) Annotator disagreement modeling (different supervision strategies)}} \\

~\cite{sensoy2018evidential}
& \makecell{0.785\\[-1mm]\scriptsize($\pm$0.036)}
& \makecell{0.800\\[-1mm]\scriptsize($\pm$0.071)}
& \makecell{0.351\\[-1mm]\scriptsize($\pm$0.131)} \\

~\cite{rodrigues2018crowd}
& \makecell{\textbf{0.829}\\[-1mm]\scriptsize($\pm$0.009)}
& \makecell{\underline{0.744}\\[-1mm]\scriptsize($\pm$0.029)}
& \makecell{0.293\\[-1mm]\scriptsize($\pm$0.064)} \\

~\cite{tanno2019confusion}
& \makecell{0.805\\[-1mm]\scriptsize($\pm$0.014)}
& \makecell{0.929\\[-1mm]\scriptsize($\pm$0.017)}
& \makecell{\textbf{0.158}\\[-1mm]\scriptsize($\pm$0.116)} \\

SODA (ours)
& \makecell{\underline{0.828}\\[-1mm]\scriptsize($\pm$0.007)}
& \makecell{\textbf{0.716}\\[-1mm]\scriptsize($\pm$0.029)}
& \makecell{\underline{0.189}\\[-1mm]\scriptsize($\pm$0.088)} \\

\midrule
\multicolumn{4}{l}{\textit{(b) Uncertainty wrappers of SODA (same head and loss)}} \\

SODA + MC-Dropout
& \makecell{0.825\\[-1mm]\scriptsize($\pm$0.007)}
& \makecell{0.712\\[-1mm]\scriptsize($\pm$0.010)}
& \makecell{0.147\\[-1mm]\scriptsize($\pm$0.081)} \\

SODA + Deep Ensemble
& \makecell{0.834\\[-1mm]\scriptsize($\pm$0.001)}
& \makecell{0.693\\[-1mm]\scriptsize($\pm$0.004)}
& \makecell{0.145\\[-1mm]\scriptsize($\pm$0.018)} \\

\bottomrule
\end{tabular}}
\caption{Comparison of disagreement modeling methods and uncertainty variants.}
\label{tab:disagreement_comparison}

\end{table}

\begin{table}[t]
\centering
\resizebox{\linewidth}{!}{
\begin{tabular}{lccc}
\toprule
Evaluation setting & AUC$_{\mathrm{norm}}$ $\uparrow$ & AUC$_{\mathrm{dis}}$ $\uparrow$ & NLL $\downarrow$ \\
\midrule
Instance split & 0.903 $\pm$ 0.016 & 0.854 $\pm$ 0.024 & 0.864 $\pm$ 0.136 \\
LOPO overall$^{*}$ & 0.870 $\pm$ 0.068 & 0.831 $\pm$ 0.035 & 0.772 $\pm$ 0.315 \\
Original split & 0.913 $\pm$ 0.004 & 0.828 $\pm$ 0.007 & 0.716 $\pm$ 0.029 \\
\bottomrule
\end{tabular}}
\begin{flushleft}
\footnotesize{$^{*}$ Results are averaged over patient folds containing both normal and abnormal instances.}
\end{flushleft}
\caption{Generalization across different data split protocols.}
\label{tab:lopo}

\end{table}

\begin{table}[t]
\centering
\resizebox{\linewidth}{!}{
\begin{tabular}{l ccc}
\toprule
& \multicolumn{3}{c}{\textit{Contested samples (\%)}} \\
\cmidrule(lr){2-4}
Method & Conf. $\downarrow$ & Cau. & Warn. $\uparrow$ \\
\midrule
\multicolumn{4}{l}{\textit{Sperm morphology classifiers (majority-vote supervision)}}\\

~\cite{riordon2019} 
& \makecell{5.3\\[-1mm]\scriptsize($\pm$2.1)} 
& \makecell{20.9\\[-1mm]\scriptsize($\pm$3.4)} 
& \makecell{73.8\\[-1mm]\scriptsize($\pm$1.5)} \\

~\cite{shahali2024} 
& \makecell{29.7\\[-1mm]\scriptsize($\pm$22.0)} 
& \makecell{16.9\\[-1mm]\scriptsize($\pm$5.5)} 
& \makecell{53.4\\[-1mm]\scriptsize($\pm$26.3)} \\

\midrule
\multicolumn{4}{l}{\textit{Disagreement-aware methods (matched backbone and seeds)}}\\
~\cite{rodrigues2018crowd} 
& \makecell{\underline{0.9}\\[-1mm]\scriptsize($\pm$1.2)} 
& \makecell{18.8\\[-1mm]\scriptsize($\pm$2.6)} 
& \makecell{\textbf{80.3}\\[-1mm]\scriptsize($\pm$1.9)} \\

~\cite{sensoy2018evidential} 
& \makecell{2.8\\[-1mm]\scriptsize($\pm$2.1)} 
& \makecell{22.8\\[-1mm]\scriptsize($\pm$3.6)} 
& \makecell{\underline{74.4}\\[-1mm]\scriptsize($\pm$4.9)} \\

\midrule
\textbf{SODA (ours)} 
& \makecell{\textbf{0.6}\\[-1mm]\scriptsize($\pm$0.8)} 
& \makecell{19.1\\[-1mm]\scriptsize($\pm$3.0)} 
& \makecell{\textbf{80.3}\\[-1mm]\scriptsize($\pm$3.2)} \\

\bottomrule
\end{tabular}}
\caption{Distribution of 64 contested instances across disagreement tiers (\textit{Confident}, \textit{Caution}, and \textit{Warning}).}
\label{tab:tier_composition}

\end{table}

\begin{table}[t]
\centering
\resizebox{\linewidth}{!}{
\begin{tabular}{lccccc}
\toprule
Method
& AUC$_{\mathrm{norm}}$ $\uparrow$
& $F_2$ $\uparrow$
& AUC$_{\mathrm{dis}}$ $\uparrow$
& NLL $\downarrow$
& IntCal$_{\mathrm{cont}}$ $\downarrow$ \\
\midrule

Hard-binary BCE
& \makecell{\textbf{0.925}\\[-1mm]\scriptsize($\pm$0.007)}
& \makecell{0.392\\[-1mm]\scriptsize($\pm$0.048)}
& \makecell{0.810\\[-1mm]\scriptsize($\pm$0.009)}
& \makecell{0.793\\[-1mm]\scriptsize($\pm$0.016)}
& \makecell{\underline{0.316}\\[-1mm]\scriptsize($\pm$0.043)} \\

Soft-label BCE
& \makecell{\underline{0.923}\\[-1mm]\scriptsize($\pm$0.007)}
& \makecell{\underline{0.503}\\[-1mm]\scriptsize($\pm$0.016)}
& \makecell{\textbf{0.829}\\[-1mm]\scriptsize($\pm$0.009)}
& \makecell{\underline{0.745}\\[-1mm]\scriptsize($\pm$0.029)}
& \makecell{0.354\\[-1mm]\scriptsize($\pm$0.126)} \\

SODA (ours)
& \makecell{0.913\\[-1mm]\scriptsize($\pm$0.004)}
& \makecell{\textbf{0.506}\\[-1mm]\scriptsize($\pm$0.020)}
& \makecell{\underline{0.828}\\[-1mm]\scriptsize($\pm$0.007)}
& \makecell{\textbf{0.716}\\[-1mm]\scriptsize($\pm$0.029)}
& \makecell{\textbf{0.189}\\[-1mm]\scriptsize($\pm$0.088)} \\

\bottomrule
\end{tabular}}
\caption{Comparison of supervision strategies.}
\label{tab:supervision_target}

\end{table}


\begin{figure*}
    \centering
    \includegraphics[width=\textwidth]{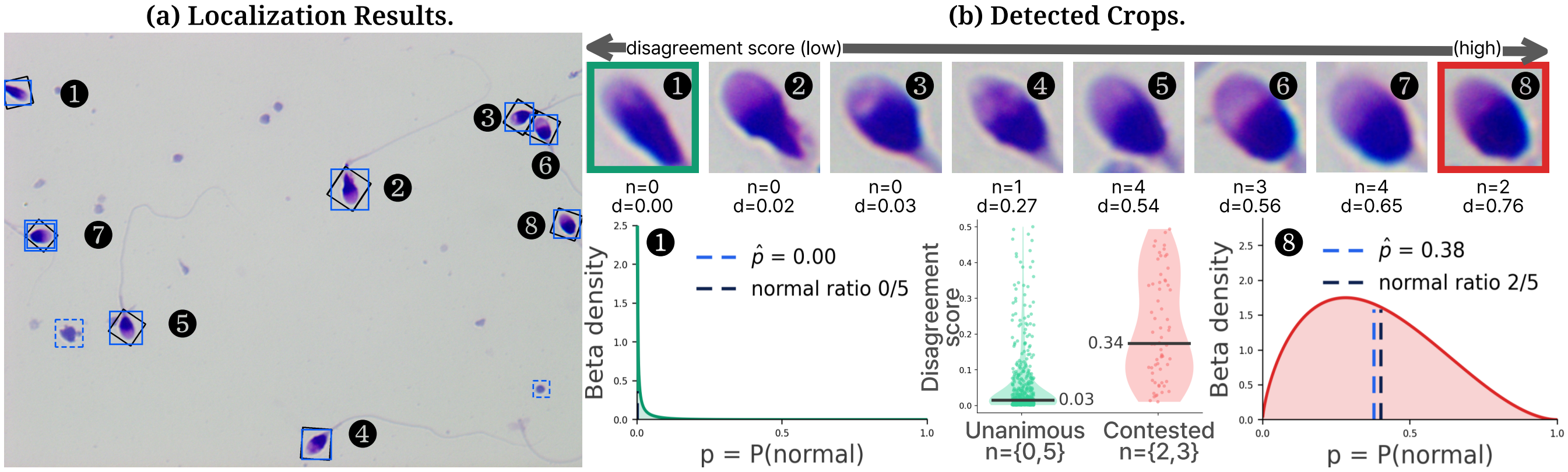}
    \caption{Qualitative analysis of SODA. (a) Detection results with ground truth boxes; dashed boxes indicate errors. (b) Disagreement-ranked crops with GT normal votes and predicted score distributions.}
    \label{fig:qualitative}
\end{figure*}

\subsubsection{Disagreement Score Analysis}

We evaluate whether the proposed disagreement score effectively ranks samples according to annotator disagreement by dividing the Detect-bbox test instances into three tertile-based tiers (\textit{Confident}, \textit{Caution}, and \textit{Warning}).
Table~\ref{tab:tier_composition} summarizes the distribution of contested instances across the three tiers.
Under random ranking, contested instances ($n\in\{2,3\}$) would be uniformly distributed across tiers.
Instead, 80.3\% of contested instances ($n\in\{2,3\}$) are concentrated in the \textit{Warning} tier, whereas only 0.6\% fall into the \textit{Confident} tier, demonstrating effective prioritization of ambiguous samples.

Compared with majority-vote baselines, SODA assigns fewer contested instances to the \textit{Confident} tier (0.6\% vs. 29.7\%~\cite{shahali2024} and 5.3\%~\cite{riordon2019}), reserving it for morphologically clear samples.
Among disagreement-aware methods, SODA achieves the highest \textit{Warning}-tier concentration (tied with CrowdLayer~\cite{rodrigues2018crowd}) and the lowest \textit{Confident}-tier assignment, outperforming the evidential approach~\cite{sensoy2018evidential}.

Table~\ref{tab:supervision_target} investigates whether modeling the full annotator vote distribution improves over vote-mean supervision.
Both Soft-label BCE and SODA use $\hat{p}$ for normality prediction and disagreement ranking, whereas SODA additionally learns vote dispersion.
SODA achieves comparable normality classification and disagreement ranking performance while reducing NLL and significantly improving IntCal on contested instances (Holm-corrected $p<0.0005$), demonstrating the benefit of modeling annotator votes beyond their mean.
Additional concentration ablations confirm the benefit of modeling extra-Binomial dispersion and learning instance-specific concentration (see Appendix~A).

\subsubsection{Localization Analysis}
We evaluate the localization module by measuring the overlap between predicted boxes $\hat{b}_j^i$ and ground-truth boxes $b_j^i$ on the test set. 
At a confidence threshold of 0.10, the detector attains a recall of 99.84\% (644/645; maximum IoU per ground-truth instance $\geq$ 0.5), achieving a mean IoU of 0.817 $\pm$ 0.090, indicating consistently tight localization.
These results indicate that the localization module provides reliable inputs for downstream prediction.

To quantify the impact of localization quality on downstream classification, we evaluate SODA using GT-bbox inputs at inference as an ideal upper bound without localization errors.
Compared with the main setting using detected crops, this upper bound improves AUC$_{\mathrm{norm}}$ from 0.913 to 0.954 and AUC$_{\mathrm{dis}}$ from 0.828 to 0.865, and NLL from 0.716 to 0.651, indicating sensitivity to localization errors.
Despite this gap, SODA achieves superior performance under detected crops compared with \cite{shahali2024} and \cite{riordon2019}, demonstrating robustness to localization-induced shifts.

\subsection{Qualitative Study}
In Fig.~\ref{fig:qualitative}, we provide an in-depth qualitative analysis with a FOV image. As shown in Fig.~\ref{fig:qualitative}(a), SODA detects most sperm heads with tight bounding boxes, with only a few missed or spurious detections. In Fig.~\ref{fig:qualitative}(b), sperm crops are ranked by the predicted disagreement score and compared with the ground-truth normal votes $n$ from the five embryologists.
Unanimous samples receive consistently low disagreement scores, whereas contested samples are ranked higher.
This demonstrates that SODA can prioritize cases with greater observer uncertainty.
Across the dataset, the violin plot further confirms this trend, showing concentrated low $d$ values for unanimous cases and broader high-$d$ distributions for non-unanimous cases.

The predicted Beta distributions illustrate how SODA represents inter-annotator disagreement.
The lowest-disagreement sample (green) shows a distribution near zero, consistent with unanimous abnormal votes ($n=0$), whereas high-disagreement samples exhibit intermediate 
normality probabilities, reflecting split opinions.
The predicted mean $\hat{p}$ reflects the observed normal vote ratio $n/5$, while the concentration $\hat{\kappa}$ provides additional information about distributional dispersion beyond the mean.

\begin{figure*}
    \centering
    \includegraphics[width=0.8\linewidth]{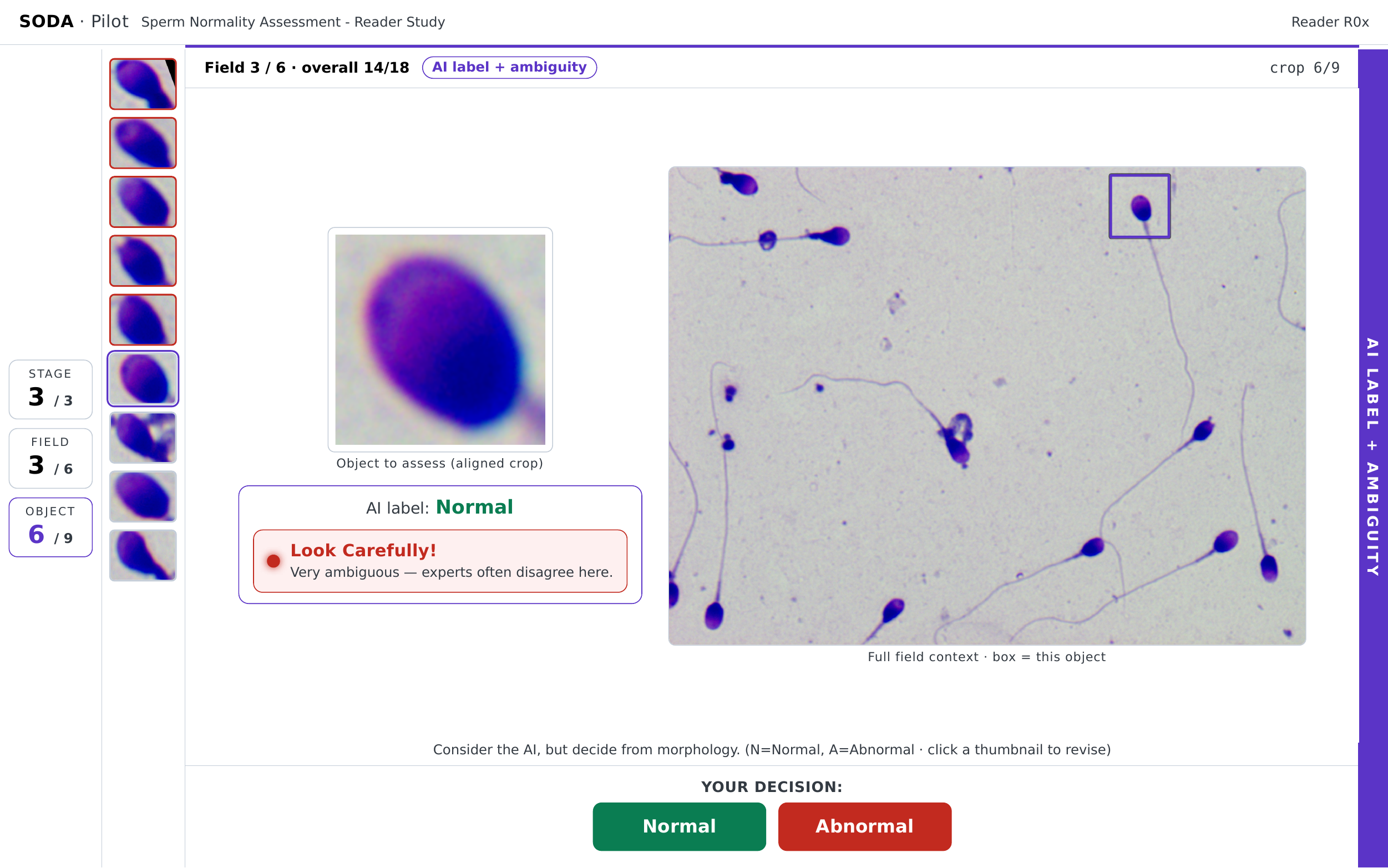}
    \caption{Clinical demonstration interface of SODA with disagreement-guided review prioritization.}
    \label{fig:demo}
\end{figure*}

\subsection{Clinical Impact}

\subsubsection{Internal Clinical Demonstration}

We developed a graphical user interface based on the SODA framework, integrating automated sperm localization, normality prediction, and disagreement-guided review to support clinical morphology assessment (Fig.~\ref{fig:demo}).
The system supports conventional manual screening, AI-assisted normality classification, and disagreement-aware assistance.
Beyond providing localized sperm crops and normality predictions, SODA organizes instances into three review tiers (\textit{Confident}, \textit{Caution}, and \textit{Warning}) according to their predicted disagreement scores.
This organization helps embryologists identify morphologically ambiguous cases requiring closer examination during screening.
As shown in Table~\ref{tab:tier_composition}, the \textit{Warning} tier captures 80.3\% of contested instances in the test set, whereas only 0.6\% fall into the \textit{Confident} tier.

We conducted an internal demonstration with five collaborating embryologists on the research team to explore the practical utility of SODA in clinical morphology assessment.
During internal use, we observed different patterns of reader agreement across the three ambiguity tiers.
Judgments on moderately ambiguous cases tended to become more consistent, whereas substantial disagreement remained in highly ambiguous cases.
These observations suggest that disagreement-aware assistance may help resolve some cases of morphological ambiguity without suppressing legitimate differences in expert interpretation.
Automated localization and normality prediction facilitated screening, while disagreement guidance appeared to redirect review effort from morphologically clear cases toward those requiring greater expert attention.
Embryologists tended to spend more time inspecting \textit{Warning} cases than \textit{Confident} cases, illustrating the potential of SODA for targeted review rather than uniform inspection of individual sperm instances.

Internal observations and feedback further suggested that disagreement guidance supported independent clinical judgment rather than passive acceptance of AI predictions.
Most collaborating embryologists preferred disagreement-aware assistance over normality predictions alone, highlighting the value of communicating morphological ambiguity alongside classification results.
These preliminary observations illustrate the potential of SODA to support efficient screening, targeted attention, and independent expert judgment.

\begin{figure}[t]
    \centering
    \includegraphics[width=\linewidth]{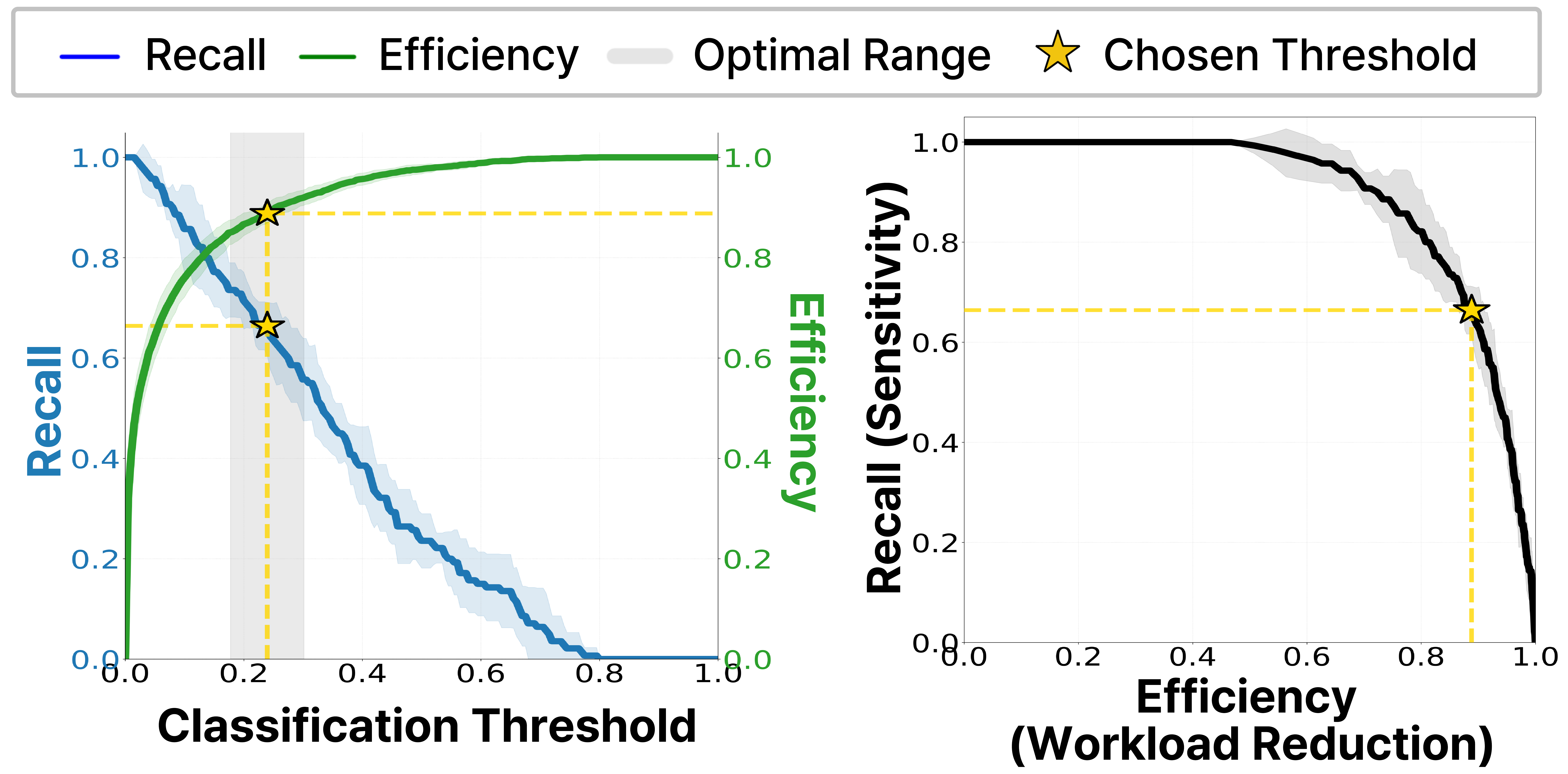}
    \caption{Recall-workload trade-off by normality thresholds.}
    \label{fig:recall_workload}
\end{figure}



\subsubsection{Clinical Deployment}

A key requirement for clinical deployment is to reduce manual review while prioritizing diagnostically challenging cases.
SODA supports this triage workflow by modeling annotator disagreement to identify ambiguous samples for selective review.

Figure~\ref{fig:recall_workload} illustrates the selection of an operating point balancing recall and review workload for clinical screening.
Here, workload denotes the proportion of sperm instances predicted as normal and prioritized for review: $\frac{\mathrm{TP}+\mathrm{FP}}{\mathrm{TP}+\mathrm{FP}+\mathrm{TN}+\mathrm{FN}}$.
At the selected operating point, SODA achieves a recall of $0.664\pm0.060$ on detected crops with an estimated candidate review workload reduction of $88.8\pm1.9\%$.
Higher recall can be achieved at the cost of additional review, requiring local threshold adjustment based on clinical needs.
Embryologists retain access to the original FOVs to assess instances missed by SODA.

We evaluate cross-dataset generalization of normality classification on three external benchmarks~\cite{chang2017scian,hushem,smids} using pre-localized crops without classifier fine-tuning.
SODA achieves a high normality AUC of 0.911 on HuSHeM, while lower AUCs on SCIAN and SMIDS suggest sensitivity to differences in image acquisition conditions across sites.
Nevertheless, local threshold recalibration using only 50 labeled target instances improves $F_2$, particularly on SMIDS (Table~\ref{tab:recal}).
The limited gain on SCIAN may be related to differences in image characteristics, including grayscale representation and crop size (35$\times$35 pixels).
Limited-label fine-tuning further improves normality discrimination and $F_2$, highlighting the potential for target-specific adaptation (see Appendix~B).

\begin{table}[t]
\centering
\resizebox{0.9\linewidth}{!}{
\begin{tabular}{l ccc c}
\toprule
& \multicolumn{3}{c}{\textit{$F_2$ score}} & \\
\cmidrule(lr){2-4}
Dataset & Source & Local & Oracle & $\mathrm{AUC}_{\mathrm{norm}}$ \\
\midrule
HuSHeM
& \makecell{0.786\\[-1mm]\scriptsize($\pm$0.037)}
& \makecell{0.794\\[-1mm]\scriptsize($\pm$0.021)}
& \makecell{0.841\\[-1mm]\scriptsize($\pm$0.019)}
& \makecell{0.911\\[-1mm]\scriptsize($\pm$0.016)} \\

SCIAN
& \makecell{0.290\\[-1mm]\scriptsize($\pm$0.162)}
& \makecell{0.322\\[-1mm]\scriptsize($\pm$0.017)}
& \makecell{0.390\\[-1mm]\scriptsize($\pm$0.024)}
& \makecell{0.672\\[-1mm]\scriptsize($\pm$0.035)} \\

SMIDS
& \makecell{0.124\\[-1mm]\scriptsize($\pm$0.081)}
& \makecell{0.817\\[-1mm]\scriptsize($\pm$0.002)}
& \makecell{0.836\\[-1mm]\scriptsize($\pm$0.001)}
& \makecell{0.735\\[-1mm]\scriptsize($\pm$0.029)} \\
\bottomrule
\end{tabular}}
\caption{Zero-shot normality prediction and local threshold recalibration on external datasets.}
\label{tab:recal}

\end{table}

\section{Conclusion}

We present SODA, a disagreement-aware framework for sperm morphology assessment that learns from annotator disagreement arising from ambiguous morphology.
Using a high-fidelity dataset with multi-expert annotations curated from a fertility center, SODA integrates localization, head alignment, and normality classification in a two-stage pipeline.
Beta-Binomial modeling captures annotator vote dispersion beyond the mean, improving vote distribution modeling and calibration on contested instances.
By modeling annotation disagreement, SODA identifies ambiguous cases for targeted expert review, supporting more efficient expert-assisted clinical screening.
Comprehensive evaluations and an internal clinical demonstration illustrate its potential for clinical integration.
Our work highlights the value of preserving annotation disagreement as clinically meaningful information rather than treating it as annotation noise, providing a foundation for reliable AI assistance that complements expert judgment in clinical practice.

\section{Ethical Statement}

Data collection and public release were approved by the Institutional Review Board of CHA Bundang Medical Center, CHA University (IRB No. 2023-05-065). All patients provided informed consent for research use and public release of de-identified data prior to collection. All data were de-identified prior to analysis. 

SODA is intended to assist rather than replace embryologists, who retain access to the original FOVs and make final assessments. Incorrect predictions and overreliance on AI may affect subsequent clinical decisions. Given the limited single-center cohort, potential performance variations across patient groups with different proportions of morphologically normal sperm, institutions, and imaging equipment remain to be investigated. Further multi-center end-to-end validation, subgroup analysis, and longitudinal clinical evaluation are needed before clinical deployment.

\section{Acknowledgments}
This work was partly supported by the Institute of Information \& Communications Technology Planning \& Evaluation (IITP-2027-RS-2020-II201819, IITP-2027-RS-2025-02304828, IITP-2027-RS-2024-00436857), the National Research Foundation of Korea (RS-2024-00342837, RS-2026-25497630), and the Ministry of Food and Drug Safety (26212mfds004), funded by the Korean government.

\bibliography{references}


\clearpage
\appendix
\setcounter{secnumdepth}{2}

\section{Additional Analysis of Beta-Binomial Modeling}
\label{app:beta_binomial}

\begin{table*}[t]
\centering
\begingroup
\small
\setlength{\tabcolsep}{3pt}
\begin{tabular}{@{}lcccc@{}}
\toprule
& All & Unanimous & One-dissent & Contested \\
& $N=640$ 
& $n\in\{0,5\}$, $N=486$ 
& $n\in\{1,4\}$, $N=90$ 
& $n\in\{2,3\}$, $N=64$ \\
\midrule
Hard-binary BCE
& $0.064\pm0.005$
& $0.010\pm0.007$
& $0.185\pm0.028$
& $0.316\pm0.043$ \\

Soft-label BCE
& $0.052\pm0.013$
& $\mathbf{0.008\pm0.006}$
& $0.130\pm0.054$
& $0.354\pm0.126$ \\

SODA (ours)
& $\mathbf{0.029\pm0.019}$
& $\mathbf{0.008\pm0.004}$
& $\mathbf{0.118\pm0.067}$
& $\mathbf{0.189\pm0.088}$ \\
\midrule
$\Delta$ vs.\ Soft [95\% CI]
& $-0.022$ [$-0.030$, $-0.015$]
& $0.000$ [$-0.009$, $+0.004$]
& $-0.012$ [$-0.047$, $+0.021$]
& $-0.165$ [$-0.196$, $-0.134$] \\

\quad $p_{\mathrm{Holm}}$ (seed wins)
& $<0.0005$ (4/5)
& $1.000$ (1/5)
& $1.000$ (3/5)
& $<0.0005$ (5/5) \\

$\Delta$ vs.\ Hard [95\% CI]
& $-0.035$ [$-0.048$, $-0.022$]
& $-0.002$ [$-0.017$, $+0.007$]
& $-0.067$ [$-0.135$, $-0.004$]
& $-0.128$ [$-0.207$, $-0.060$] \\

\quad $p_{\mathrm{Holm}}$ (seed wins)
& $<0.0005$ (5/5)
& $0.783$ (3/5)
& $0.071$ (4/5)
& $<0.0005$ (4/5) \\
\bottomrule
\end{tabular}
\endgroup
\caption{Interval calibration error across vote strata.}
\label{tab:intcal_strata_sig}
\end{table*}

\begin{table*}[t]
\centering
\begingroup
\small
\setlength{\tabcolsep}{4pt}
\begin{tabular}{@{}lccccc@{}}
\toprule
& \multicolumn{2}{c}{Vote NLL $\downarrow$}
& \multicolumn{2}{c}{IntCal $\downarrow$}
& \\
\cmidrule(lr){2-3}
\cmidrule(lr){4-5}
Predictive distribution
& All & Contested & All & Contested & Width \\
& $N=640$ & $N=64$ & $N=640$ & $N=64$ & Contested \\
\midrule

Binomial ($\kappa\to\infty$)
& $0.770\pm0.044$
& $2.797\pm0.420$
& $0.059\pm0.016$
& $0.321\pm0.081$
& 3.29 \\

Beta-Binomial, global $\kappa_0$
& $0.721\pm0.030$
& $\mathbf{2.507\pm0.238}$
& $0.033\pm0.019$
& $0.190\pm0.090$
& 3.92 \\

Beta-Binomial, learned $\hat{\kappa}_i$ (SODA)
& $\mathbf{0.716\pm0.029}$
& $2.547\pm0.226$
& $\mathbf{0.029\pm0.019}$
& $\mathbf{0.189\pm0.088}$
& 3.99 \\

\midrule
Beta-Binomial, global $\kappa_0$ (oracle)
& $0.720\pm0.031$
& $2.494\pm0.248$
& $0.036\pm0.018$
& $0.205\pm0.086$
& 3.83 \\

Beta-Binomial, shuffled $\hat{\kappa}_i$
& $0.722\pm0.031$
& $2.505\pm0.244$
& $0.035\pm0.019$
& $0.201\pm0.089$
& 3.85 \\
\bottomrule
\end{tabular}
\endgroup
\caption{Concentration ablation with fixed predicted means.}
\label{tab:conc_ablation}
\end{table*}

\subsection{Relationship to Soft-label BCE}
\label{app:soft_bce}

For a normal vote count $n$ among $K$ annotators,
Soft-label BCE minimizes
\begin{equation}
\mathcal{L}_{\mathrm{BCE}}
=
-\frac{n}{K}\log\hat{p}
-\left(1-\frac{n}{K}\right)\log(1-\hat{p}).
\end{equation}
This is equivalent to optimizing the Binomial
negative log-likelihood up to a constant and scaling factor.

The Beta-Binomial distribution generalizes the
Binomial distribution by introducing a learnable
concentration parameter $\hat{\kappa}$.
For the same $\hat{p}$, both distributions have an 
expected vote count of $\mathbb{E}[n]=K\hat{p}$, 
while the Beta-Binomial vote-count variance is given by
\begin{equation}
\mathrm{Var}(n)
=
K\hat{p}(1-\hat{p})
\frac{K+\hat{\kappa}}{1+\hat{\kappa}}.
\end{equation}

As $\hat{\kappa}\rightarrow\infty$, the Beta-Binomial
distribution converges to the Binomial distribution.
For finite $\hat{\kappa}$, the model captures
additional vote-count dispersion beyond that
determined by the predicted mean alone. A smaller concentration permits greater dispersion
without altering the expected vote count.

\subsection{Additional Review Prioritization Analysis}
\label{app:fixed_budget}

When distinguishing contested ($n\in\{2,3\}$) from
unanimous ($n\in\{0,5\}$) instances, SODA achieves
an AUC of $0.873\pm0.008$ with detected crops and
0.926 with GT crops.

We compare Soft-label BCE and SODA using the identical
mean-based disagreement score for review prioritization.
At a review budget of 20\% of all detected test instances,
Soft-label BCE and SODA retrieve 62.2\% and 57.2\%
of contested instances, respectively, and we observe no
statistically significant difference.

These results suggest that vote-mean supervision is
effective for disagreement ranking, while the additional
benefit of Beta-Binomial modeling lies in annotator vote
distribution prediction and calibration.

\subsection{Analysis of the Concentration Parameter}
\label{app:concentration}

We analyze the relationship between the predicted
concentration parameter $\hat{\kappa}$ and observed
annotation disagreement.

The mean concentration decreases from 6.99 for
unanimous ($n=0,5$) to 5.77 for one-dissent ($n=1,4$)
and 5.19 for contested ($n=2,3$) instances.
However, $\hat{\kappa}$ provides limited additional
discrimination among instances with similar
$\hat{p}$ values (AUC: 0.474--0.540).

We therefore use $\hat{p}$ for disagreement ranking
and retain $\hat{\kappa}$ to model vote-count
dispersion beyond the mean.

\subsection{Vote Distribution Calibration}
\label{app:vote_calibration}

For BCE baselines, vote-count distributions are
constructed as $\mathrm{Binomial}(K,\hat{p})$,
whereas SODA directly predicts a
Beta-Binomial distribution.
We evaluate calibration using the randomized
probability integral transform (PIT) to account
for the discrete nature of annotator vote counts.
Given a predicted cumulative distribution $F$
and an observed vote count $n$, the randomized
PIT value is defined as
\begin{equation}
u=F(n-1)+v[F(n)-F(n-1)],
\quad v\sim\mathrm{Uniform}(0,1).
\end{equation}

Interval calibration error (IntCal) measures
the absolute deviation of empirical coverage
within the central PIT interval $[0.05,0.95]$
from the nominal coverage of 90\%.
We estimate coverage using 200 randomized PIT draws
per instance and report IntCal over all 640 detected
test instances and separately across three vote strata:
unanimous ($n=0,5$), one-dissent ($n=1,4$),
and contested ($n=2,3$).
Stratum-specific IntCal serves as a descriptive
coverage diagnostic across levels of observed disagreement.
Because these strata are defined by realized vote counts,
their coverage errors do not imply formal conditional
calibration guarantees. Overall IntCal and vote NLL
complement these diagnostics.

We report the mean and standard deviation over five seeds.
We assess differences using two-sided paired FOV-cluster
bootstrap tests with 4,000 resamples of the 82 test FOVs,
applying Holm correction across the four evaluation
subsets within each comparison. In Table~\ref{tab:intcal_strata_sig},
$\Delta$ denotes the IntCal difference between SODA and the
corresponding BCE baseline, with negative values favoring SODA.
Seed wins indicate the number of seeds in which SODA achieves
lower IntCal than the corresponding baseline.

As shown in Table~\ref{tab:intcal_strata_sig},
SODA reduces IntCal relative to Soft-label
BCE from 0.052 to 0.029 overall and from 0.354
to 0.189 on contested instances.
Improvements over both BCE baselines are
statistically significant for all detected test instances
and the contested subset after Holm correction.
Together with the lower vote NLL reported in the
main text, these results demonstrate the benefit
of modeling annotator vote distributions
beyond their mean.

\subsection{Concentration Ablation}
\label{app:concentration_ablation}

To isolate the contribution of concentration
to vote distribution modeling, we fix the predicted
mean $\hat{p}_i$ from each trained SODA
checkpoint and vary only the concentration
parameter $\kappa$ at inference.
We compare three predictive distributions:

\begin{itemize}
    \item \textit{Binomial}: Removes extra-Binomial
    dispersion by taking $\kappa\rightarrow\infty$.

    \item \textit{Global Beta-Binomial}:
    Uses a shared concentration $\kappa_0$
    selected by minimizing validation vote NLL.

    \item \textit{Learned Beta-Binomial}:
    Uses the original instance-specific
    concentration $\hat{\kappa}_i$ predicted
    by SODA.
\end{itemize}

The validation-fitted global concentration $\kappa_0$
has a median of 5.3 across five seeds (range: 4.6--6.5).
We additionally fit a global concentration by minimizing
test vote NLL as an oracle reference and randomly
permute the learned concentrations across instances
(20 permutations per seed).
The permutation preserves the marginal concentration
distribution while removing its instance-specific assignment.
All variants share identical normality and disagreement
scores by construction.
We use the same evaluation and bootstrap protocols
as in Section~\ref{app:vote_calibration},
with Holm correction across four subsets for each
metric and pairwise comparison.
We report the mean 90\% predictive interval width on
contested instances. Bold values in Table~\ref{tab:conc_ablation}
indicate the best NLL or IntCal among the three primary variants.
Beta-Binomial variants produce wider predictive intervals,
reflecting additional vote-count dispersion.

Table~\ref{tab:conc_ablation} shows that introducing
a global concentration reduces overall vote NLL
from 0.770 to 0.721 and contested IntCal from
0.321 to 0.190, demonstrating the contribution
of extra-Binomial dispersion modeling.

Learning instance-specific concentration further
reduces overall NLL to 0.716 and overall IntCal
to 0.029 compared with the validation-fitted
global concentration (Holm-corrected $p=0.034$
and $p=0.022$, respectively).
Although the improvement in contested IntCal
over global concentration is not significant,
and global concentration achieves lower
contested NLL, the learned concentration
provides additional benefits in overall
distribution modeling.

Moreover, permuting the learned concentrations
increases overall NLL and contested IntCal
(Holm-corrected $p=0.045$ and $p=0.009$, respectively),
indicating that instance-specific concentration
contributes to distributional prediction beyond
its marginal distribution.

These results demonstrate that Beta-Binomial
modeling effectively captures vote-count dispersion beyond
the predicted mean alone, with additional benefits
from learning instance-specific concentration.

\section{Generalization Evaluation}
\label{app:generalization}

\subsection{Patient-Level Generalization}
\label{app:patient_generalization}

We evaluate generalization under three data-splitting
strategies: the original patient-disjoint split,
leave-one-patient-out (LOPO), and an instance-level split.
The original split separates patients across training,
validation, and test sets, whereas LOPO evaluates
generalization by holding out individual patients.
The instance-level split allows patient overlap between
sets and serves as a reference setting rather than
an evaluation of unseen-patient generalization.

The original split contains nine training, four validation,
and three test patients. In the LOPO evaluation, the results
reported in the main text are averaged over patient folds
containing both normal and abnormal instances. We focus on
normality AUC, disagreement AUC, and vote NLL to compare
discrimination and distribution modeling without imposing a common classification threshold. These
splits do not establish robustness to institutional shifts.

\subsection{External Generalization and Threshold Recalibration}
\label{app:external_recalibration}

External evaluation is performed using the trained classifier
without updating model parameters. We use pre-localized crops
from the three external benchmarks to assess the transfer of
normality classification independently of sperm localization.
To isolate the effect of threshold selection from model
adaptation, we keep the predicted normality scores fixed and
compare three strategies:

\begin{itemize}
    \item \textit{Source}: The threshold selected by
    maximizing $F_2$ on the source validation set.

    \item \textit{Local}: The threshold reselected by
    maximizing $F_2$ on 50 randomly sampled labeled
    target instances and evaluated on the remaining
    target instances.

    \item \textit{Oracle}: The optimal threshold selected
    using target evaluation labels, serving as a
    reference upper bound for threshold selection.
\end{itemize}

The local strategy adjusts only the decision threshold without
retraining the classifier. Since the underlying normality
scores remain fixed, threshold recalibration changes the
binary predictions but does not improve score ranking on a
fixed evaluation set. The resulting $F_2$ differences reflect threshold selection,
whereas AUC assesses threshold-independent discrimination.
The oracle is a retrospective reference, not a deployable strategy.

The external benchmarks lack individual multi-annotator votes.
Thus, these experiments assess normality classification under
domain shift, but do not directly evaluate transfer of disagreement
modeling or end-to-end localization.

\subsection{Additional Target-Domain Adaptation}
\label{app:target_adaptation}

We investigate limited-label fine-tuning for target-domain adaptation beyond simple threshold recalibration.
For each external dataset, we sample $n$ labeled instances through stratified sampling and evaluate on the remaining target instances.
We fine-tune the entire classifier for 15 epochs using Adam, with a learning rate of $2\times10^{-5}$, weight decay of $10^{-4}$, and batch size of 16.
Binary labels are mapped to unanimous vote counts for Beta-Binomial supervision.
The decision threshold is selected by maximizing $F_2$
on two-fold cross-fitted predictions from the local set.
The final classifier is fine-tuned on the entire local
set and evaluated on the remaining target instances
using the selected threshold.
Experiments are repeated using five checkpoints and three distinct local draws per checkpoint.

Table~\ref{tab:ext-ft} compares full classifier fine-tuning (FT) with threshold recalibration (Recal.) at selected label budgets, using identical local and evaluation sets.
Fine-tuning improves $F_2$ by 0.100 on SCIAN, 0.046 on SMIDS, and 0.089 on HuSHeM using 200, 50, and 100 labeled instances, respectively.
Normality AUC also improves across all three datasets, demonstrating improved discrimination beyond threshold adjustment.
These results highlight the potential for target-specific adaptation with limited labeled data.
The 95\% checkpoint-bootstrap confidence intervals
for $\Delta F_2$ exclude zero for all three reported
settings, without correction for multiple comparisons.

Unlike the fixed 50-label recalibration experiment described
in Section~\ref{app:external_recalibration}, the fine-tuning
comparison uses selected label budgets for each dataset.
This distinction is important because the recalibration
results at different label budgets need not coincide with
those reported in the main text. However, binary supervision on external datasets does not
establish whether fine-tuning preserves the calibration of
multi-annotator vote distributions.

\begin{table}[t]
\centering

\begingroup
\small
\setlength{\tabcolsep}{2pt}
\renewcommand{\arraystretch}{1.1}
\begin{tabular}{@{}lccccc@{}}
\toprule
& & \multicolumn{2}{c}{AUC$_{\mathrm{norm}}\uparrow$}
& \multicolumn{2}{c}{$F_2\uparrow$} \\
\cmidrule(lr){3-4}
\cmidrule(lr){5-6}
Dataset & Labels & Recal. & FT & Recal. & FT \\
\midrule
HuSHeM & 100
& \shortstack{0.916\\($\pm$0.025)}
& \shortstack{\textbf{0.980}\\($\pm$0.011)}
& \shortstack{0.825\\($\pm$0.033)}
& \shortstack{\textbf{0.914}\\($\pm$0.031)} \\
SCIAN & 200
& \shortstack{0.671\\($\pm$0.033)}
& \shortstack{\textbf{0.832}\\($\pm$0.023)}
& \shortstack{0.342\\($\pm$0.047)}
& \shortstack{\textbf{0.443}\\($\pm$0.097)} \\
SMIDS & 50
& \shortstack{0.735\\($\pm$0.026)}
& \shortstack{\textbf{0.901}\\($\pm$0.012)}
& \shortstack{0.811\\($\pm$0.021)}
& \shortstack{\textbf{0.857}\\($\pm$0.029)} \\
\bottomrule
\end{tabular}
\endgroup
\caption{External normality classification results.}
\label{tab:ext-ft}
\end{table}

\subsection{Recall-Workload Trade-off}
\label{app:recall_workload}

We evaluate the trade-off between normal sperm recall and
review workload by varying the normality decision threshold
$\tau$. We compute confusion matrix counts against majority-vote
normality labels.
Normal sperm recall and candidate review workload are
respectively defined as
\begin{align}
R(\tau) &= \frac{\mathrm{TP}}{\mathrm{TP}+\mathrm{FN}}, \\
W(\tau) &= \frac{\mathrm{TP}+\mathrm{FP}}
{\mathrm{TP}+\mathrm{FP}+\mathrm{TN}+\mathrm{FN}}.
\end{align}
The estimated workload reduction is $1-W(\tau)$. Lowering
the threshold can increase recall at the cost of additional review.

At the suggested operating point in the main text, SODA
achieves recall of $0.664\pm0.060$ with an estimated workload
reduction of $88.8\pm1.9\%$ on detected crops. This corresponds
to a candidate review workload of $11.2\pm1.9\%$ under the
assumed prioritization strategy. The workload estimate
quantifies the number of candidates rather than the time
required for clinical assessment, and does not account for
additional review of ambiguous cases. Thus, it does not
represent a measured reduction in total clinical effort.

The normality threshold prioritizes normal candidates, whereas
disagreement tiers identify ambiguous instances for closer
inspection. Embryologists retain access to the original FOVs
and can examine instances outside the candidate set.

The suggested operating point is illustrative rather than a
clinically established threshold. The reported trade-off is
based on matched detected instances and excludes localization
misses and unmatched false detections. Further end-to-end
evaluation is needed to select a suitable clinical threshold.

\end{document}